\documentclass[letterpaper, 10 pt, conference]{ieeeconf}  %

\IEEEoverridecommandlockouts                              %

\usepackage[T1]{fontenc}
\usepackage{graphics} %
\usepackage{epsfig} %
\usepackage{mathptmx} %
\usepackage{times} %
\usepackage{amsmath} %
\usepackage{amssymb}  %
\usepackage{booktabs,threeparttable,makecell,array}

\usepackage{multirow}
\usepackage[table,xcdraw]{xcolor}
\usepackage{threeparttable}
\usepackage{eucal}
\usepackage{balance}
\usepackage{mathrsfs}  
\usepackage{comment}
\usepackage[noend]{algpseudocode}
\usepackage{float}
\usepackage{textcomp}
\usepackage{mathcomp}
\usepackage{bm}
\usepackage{cite} %
\usepackage{booktabs}
\usepackage{url}
\usepackage{hyperref}
\usepackage{comment}
\usepackage[whole]{bxcjkjatype} %
\usepackage{threeparttable} %
\usepackage{subcaption}
\usepackage{afterpage}
\usepackage[section]{placeins} %
\usepackage{lipsum}
\usepackage[ruled,vlined,linesnumbered]{algorithm2e}
\SetCommentSty{textit}
\DontPrintSemicolon

\hypersetup{
    pdfauthor={},
    pdftitle={Annealed Particle Consensus for Multimodal Motion Planning}, 
    pdfcreator={}, 
    pdfproducer={}
}

\usepackage{array}

\renewcommand{\vec}[1]{\mathbf{#1}}
\newcommand{\mat}[1]{\bm{#1}}

\title{\LARGE \bf
Annealed Particle Consensus for Multimodal Motion Planning
}
\author{
Mizuho Aoki$^{1}$, Taku Okawara$^{1}$, Aoki Takanose$^{1}$, Kenji Koide$^{1}$, Shuji Oishi$^{1}$, and Masashi Yokozuka$^{1}$%
\thanks{$^{1}$Department of Information Technology and Human Factors, 
the National Institute of Advanced Industrial Science and Technology, Tsukuba, Ibaraki, Japan,  {\tt\small mizuho.aoki@aist.go.jp}}%
}

\begin{document}

\maketitle
\thispagestyle{empty}
\pagestyle{empty}

\begin{abstract}
Sampling-based model predictive control (MPC) requires efficient exploration of high-dimensional control-sequence spaces under a limited sampling budget. A key challenge is to refine multiple promising solution candidates while preserving sufficient diversity among them. We propose Annealed Particle Consensus (APC), a unified framework that promotes consensus within promising solution regions while preserving diversity across them. By varying its parameters, APC continuously interpolates between single-mode exploitation and multimodal exploration. We evaluate APC on navigation tasks with unicycle and omnidirectional vehicle models, as well as on quadruped locomotion. Despite substantial differences in the degree of multimodality required across these tasks, APC can be adapted to each task through black-box parameter tuning within the same framework. APC outperforms existing methods across most benchmark settings and performs consistently well across all evaluated tasks. Finally, real-world experiments with dynamic obstacles demonstrate the practical applicability of APC.
\end{abstract}

\section{Introduction}
\label{sec:introduction}

\begin{figure}[t]
\centering
\includegraphics[width=1.0\linewidth]{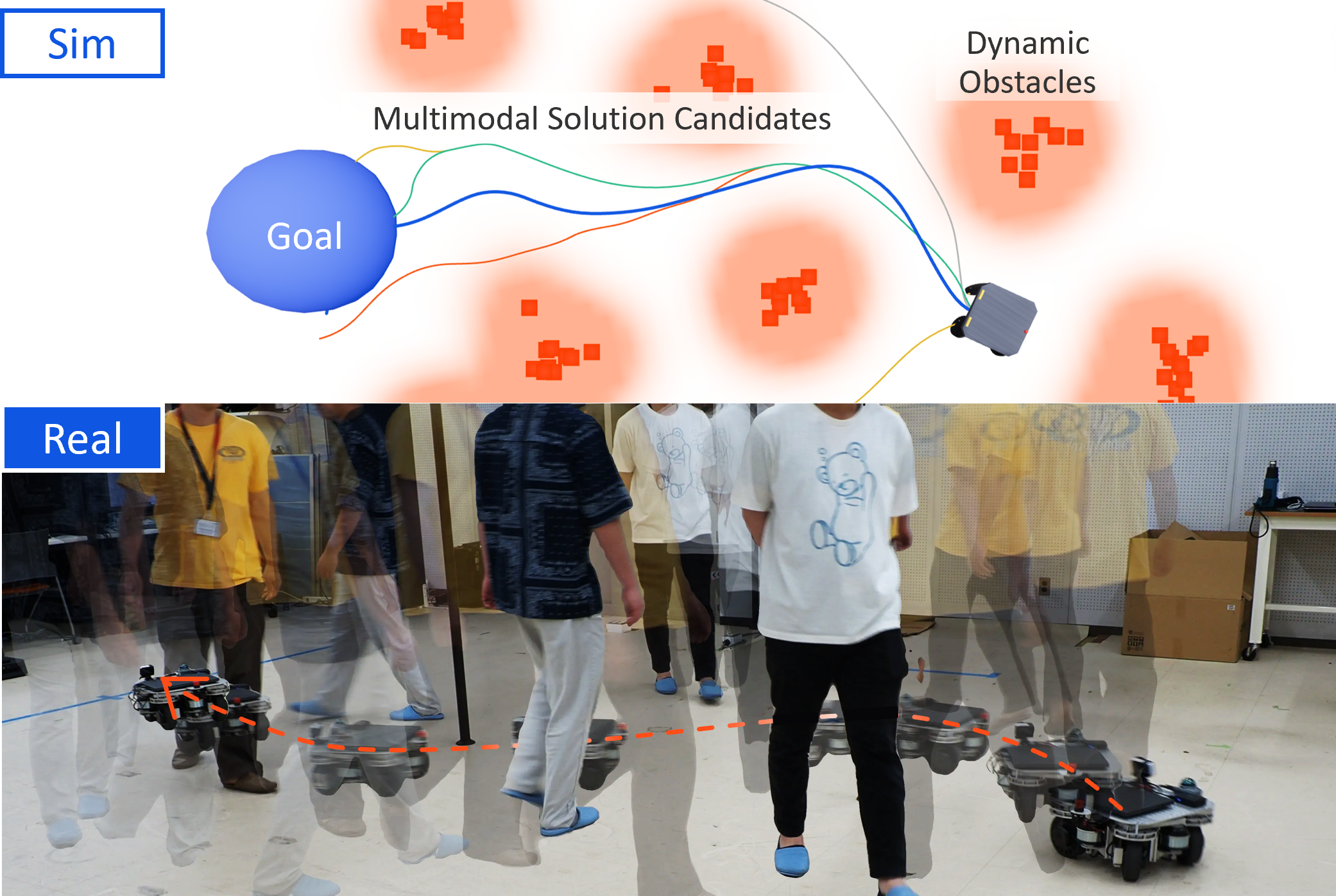}
\caption{Annealed Particle Consensus (APC) maintains multiple candidate solutions, as exemplified here in dynamic obstacle avoidance. In the real-world scene, an omnidirectional rover smoothly navigates among walking pedestrians.} %
\label{fig:teaser}
\vspace{-5mm}
\end{figure}

Sampling-based model predictive control (MPC) provides a flexible approach to real-time optimal control of complex robotic systems.
Without requiring gradients of the dynamics or the objective, it can accommodate nonlinear dynamics, contacts, and nonsmooth objectives.
Advances in parallel physics simulation and GPU computing have enabled applications to challenging tasks including whole-body locomotion of quadrupedal robots~\cite{wholebodymppi_icra2025,dialmpc_icra2025}.

However, sampling-based MPC must explore a high-dimensional control-sequence space under a limited sampling budget at each control interval.
Since sufficiently dense coverage of this space is infeasible, control performance critically depends on where the available samples are allocated.
This issue becomes particularly important when a nonconvex optimal control problem admits multiple promising solution hypotheses.
In receding-horizon control, retaining alternative hypotheses can be valuable because their relative quality may change as the state, prediction horizon, or environment evolves.
At the same time, sufficient sampling effort must be devoted to refining each hypothesis, since coarse exploration may not reliably reveal which hypothesis will yield the best solution after local refinement.
Thus, a limited sampling budget must balance inter-hypothesis diversity for preserving alternative solutions with local refinement for improving each hypothesis.

Existing approaches adopt different strategies for this trade-off.
Methods based on repulsive interactions among particles~\cite{svmpc_corl2020} can maintain multiple solution hypotheses in distinct promising regions of the control-sequence space, but distributing a finite sampling budget across multiple hypotheses reduces the effort available to refine each one.
In contrast, methods that update a single sampling distribution according to trajectory costs~\cite{mppi_tro2018} can efficiently refine a single solution hypothesis by concentrating samples around promising control sequences.
Annealed sampling evolution~\cite{dialmpc_icra2025} further strengthens this process by transitioning from broad exploration to local refinement, improving the ability to identify and refine a promising hypothesis.
However, varying the overall concentration of the sampling distribution is distinct from adjusting how limited sampling effort is allocated between maintaining multiple hypotheses and refining each hypothesis.
This motivates a mechanism for continuously adjusting the balance between inter-hypothesis diversity and local refinement.

We propose Annealed Particle Consensus (APC), which unifies \textit{diversity} for preserving alternative solution hypotheses with \textit{local consensus} for refining each hypothesis.
This combination allows the limited sampling budget to be flexibly allocated between preserving multiple hypotheses and locally refining them.
The relative strength of diversity and consensus provides a continuous design parameter controlling search behaviors from single-mode exploitation to multimodal exploration, without requiring explicit mode clustering.
The main contributions of this work are threefold:
\begin{itemize}
\item We formulate APC as an MPC solver that jointly models mode diversity and local consensus. As special cases, it yields SVGD-based extensions of MPPI and DIAL-MPC, which we call SV-MPPI and SV-DIAL, respectively.
\item Across navigation and locomotion tasks, we show that the desirable degree of search multimodality is task dependent. Whereas existing methods are often specialized to particular points along the diversity--consensus trade-off, APC unifies these behaviors under a common parameterization, enabling task-appropriate search behaviors.
\item APC is deployed on a physical robot in a real-world navigation task with dynamic obstacles.
\end{itemize}
Source code for the APC algorithm will be made publicly available upon acceptance of this work.

\section{Related Work}

\subsection{Sampling-Based MPC}
\label{sec:related_work_a}

Sampling-based MPC does not require differentiable dynamics or objective functions and is therefore applicable to a broad class of control problems.
Its main limitation is the rapid growth in the number of samples required as the search-space dimension increases.
CEM~\cite{cem_rss2011} and MPPI~\cite{mppi_tro2018} address this issue by iteratively concentrating samples in promising regions.
DIAL-MPC~\cite{dialmpc_icra2025} further introduces diffusion-inspired annealing, allowing the search to shift from broad exploration to local refinement.

Recent advances in computing hardware and parallel simulation have improved the practicality of sampling-based MPC for high-dimensional systems.
GPU-based simulators such as MuJoCo/MJX~\cite{mujoco} allow large batches of rollouts to be evaluated within each MPC update. %
This computational capacity has enabled real-time implementations of MPPI~\cite{wholebodymppi_icra2025} and DIAL-MPC~\cite{dialmpc_icra2025} using the whole-body dynamics of quadruped robots.

\subsection{Multimodality in MPC}
\label{sec:related_work_b}

Particle-based probabilistic inference provides a direct way to retain multiple candidate solutions in MPC.
SVGD~\cite{svgd_neurips2016} approximates a target distribution with a finite set of interacting particles and has been applied to optimal control~\cite{svgmppi_icra2024,svmpc_corl2020}.
In particular, SV-MPC~\cite{svmpc_corl2020} applies SVGD to policy parameters and explicitly represents a multimodal posterior using multiple policy particles.

SV-MPC mainly represents each policy by a Gaussian and treats its mean as the inference variable.
Although some details differ, its formulation is closely related to the SV-MPPI variant derived in this work, which we therefore use as the corresponding comparison in our experiments.
Both formulations use a fixed covariance, leaving the exploration scale unchanged throughout optimization.
DIAL-MPC~\cite{dialmpc_icra2025} instead anneals exploration from broad search to local refinement. Building on this idea, our method combines annealed exploration with multimodal solution search.

\subsection{Consensus-Based Optimization}
\label{sec:related_work_c}

Consensus-Based Optimization (CBO)~\cite{cbo_proposal_2017} is a gradient-free global optimization method in which particles are driven toward a cost-weighted consensus point while undergoing stochastic exploration.
Under suitable assumptions on the objective and initialization, convergence in probability to a global minimizer has also been established~\cite{cbo_global_convergence_2024}.
More recently, CBO has been applied to robotic trajectory optimization, with results reported on long-horizon and high-dimensional problems~\cite{cbo_rss2026}.

Polarized CBO~\cite{pcbo_mp2025} extends CBO to preserve multiple solution modes.
Standard CBO forms a single consensus point, while Polarized CBO localizes the consensus computation so that nearby particles exert a  stronger influence.
This allows multiple consensus points to emerge and be refined without collapsing the population into a single mode.
Inspired by this mechanism, our method maintains multiple solution candidates and refines the search within each mode.

\section{Problem Setting}
\label{sec:problem_setting}

We consider a finite-horizon MPC problem with the control sequence
\begin{equation}
  \vec{U}
  =
  (\vec{u}_0,\ldots,\vec{u}_{H-1})
  \in \mathcal{U}^{H}
  \subseteq \mathbb{R}^{H d_u},
  \qquad
  \mathcal{U}\subseteq\mathbb{R}^{d_u},
\end{equation}
where $H$ is the prediction horizon, $d_u$ is the control dimension, and
$\mathcal{U}$ denotes the admissible control set.
Given an initial state $\vec{x}_0$, the objective of MPC is to find
\begin{equation}
    \vec{U}^{*}
    \in
    \arg\min_{\vec{U}\in\mathcal{U}^{H}}
    J(\vec{U};\vec{x}_0).
    \label{eq:mpc_objective}
\end{equation}

The objective $J(\vec{U};\vec{x}_0)$ is evaluated based on the predicted state trajectory
induced by the candidate control sequence $\vec{U}$.
The predicted state evolves according to a given transition model
\begin{equation}
    \vec{x}_{t+1}
    =
    f(\vec{x}_t,\vec{u}_t),
    \qquad
    \vec{x}_t \in \mathbb{R}^{d_x},
    \qquad
    t=0,\ldots,H-1,
    \label{eq:state_update}
\end{equation}
which induces the state trajectory
\begin{equation}
    \vec{X}
    =
    (\vec{x}_0,\ldots,\vec{x}_H)
    =
    \vec{F}(\vec{U};\vec{x}_0)
    \in \mathbb{R}^{(H+1)d_x}.
    \label{eq:state_traj}
\end{equation}
We assume that $J$ can be evaluated for $\vec{U}\in\mathcal{U}^{H}$, while the gradient 
$\nabla_{\vec{U}}J(\vec{U};\vec{x}_0)$ is unavailable. 
To accommodate highly nonlinear and multimodal cost landscapes, we consider sampling-based methods for solving Eq.~\eqref{eq:mpc_objective}. %

\section{Method}

\begin{figure*}[t]
\centering
\includegraphics[width=1.0\linewidth]{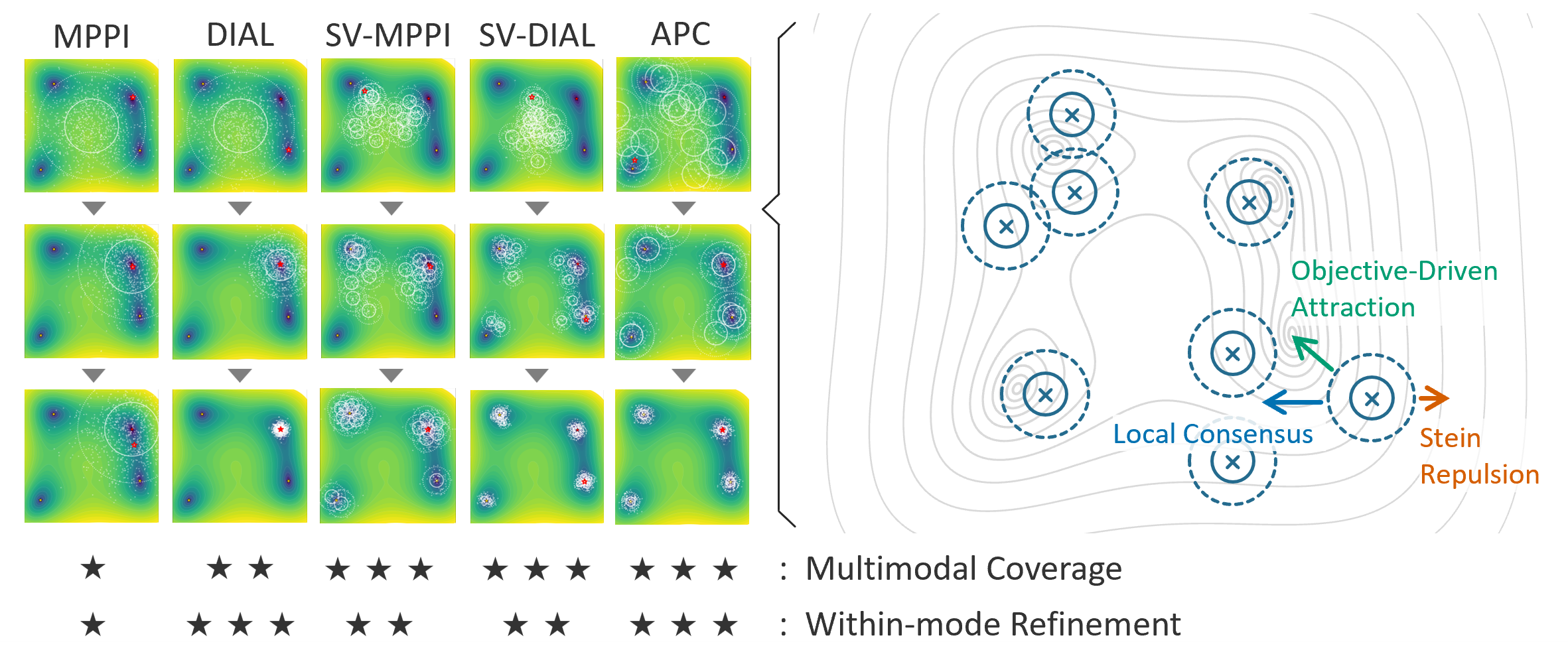} %
\caption{Illustration of sampling behaviors on a 2D multimodal objective. Left: representative optimization processes for MPPI, DIAL-MPC, SV-MPPI, SV-DIAL, and APC. While Stein repulsion helps preserve distinct solution hypotheses, APC additionally promotes local consensus among nearby particles, allowing each hypothesis to be refined effectively without collapsing distinct modes. The stars provide a qualitative illustration of multimodal coverage and local refinement and do not represent quantitative scores. Right: schematic decomposition of the APC update into 
\textcolor[HTML]{009E73}{objective-driven attraction}, 
\textcolor[HTML]{0072B2}{local consensus}, and
\textcolor[HTML]{D55E00}{Stein repulsion}.
}
\vspace{-3mm}
\label{fig:overview}
\end{figure*}

In this section, we derive our proposed Annealed Particle Consensus (APC) method and its variants, SV-DIAL and SV-MPPI, and discuss their connection to the existing MPPI and DIAL-MPC methods.

\subsection{Overview}

We formulate sampling-based optimization as probabilistic inference by
associating low-cost control sequences with high probability,
\begin{equation}
    p_{*}(\vec{U})
    \propto
    \exp\!\left(
    -J(\vec{U};\vec{x}_0)/\lambda
    \right),
    \label{eq:optimal_distribution}
\end{equation}
where $\lambda>0$ is the temperature parameter.
Following DIAL-MPC~\cite{dialmpc_icra2025}, we consider its Gaussian-smoothed
distribution
\begin{equation}
    p_{\mat{\Sigma}}(\vec{U})
    =
    (p_{*} * \phi_{\mat{\Sigma}})(\vec{U})
    =
    \int
    p_{*}(\vec{V})
    \phi_{\mat{\Sigma}}(\vec{U}-\vec{V})
    \,\mathrm{d}\vec{V},
    \label{eq:optimal_distribution_smoothed}
\end{equation}
where
$\phi_{\mat{\Sigma}}(\vec{z})
:=
\mathcal{N}(\vec{z};\vec{0},\mat{\Sigma})$.
DIAL-MPC optimizes a sequence of such smoothed distributions while
progressively reducing the proposal covariance.

This formulation is extended from a single control sequence to
$M$ control hypotheses
$\{\vec{U}_i\}_{i=1}^{M}$, represented by the empirical distribution
\begin{equation}
    q(\vec{U})
    =
    \frac{1}{M}
    \sum_{i=1}^{M}
    \delta(\vec{U}-\vec{U}_i).
    \label{eq:empirical_distribution}
\end{equation}

Figure~\ref{fig:overview} illustrates the optimization behavior that motivates APC. \textcolor[HTML]{000000}{The objective-driven update} moves the particle population toward promising regions, while \textcolor[HTML]{000000}{Stein repulsion helps preserve distinct solution hypotheses}. APC additionally introduces \textcolor[HTML]{000000}{local consensus among nearby particles}, so that particles representing a similar hypothesis can consolidate without forcing distinct hypotheses to merge. The balance among these interactions allows the search to range from concentrated local refinement to multimodal exploration.

We first derive an SV-DIAL transport toward $p_{\mat{\Sigma}}$  using Matrix SVGD~\cite{matrix_svgd_neurips2019}. APC then augments this transport with repulsion tempering and a local consensus interaction.
For a matrix-valued kernel $\mat{K}$, the particle velocity takes the
general form
\begin{equation}
    \vec{\phi}_i
    =
    \frac{1}{M}
    \sum_{j=1}^{M}
    \left[
        \mat{K}(\vec{U}_j,\vec{U}_i)
        \nabla_{\vec{U}_j}
        \log p_{\mat{\Sigma}}(\vec{U}_j)
        +
        \nabla_{\vec{U}_j}
        \cdot
        \mat{K}(\vec{U}_j,\vec{U}_i)
    \right].
    \label{eq:matrix_svgd}
\end{equation}

Eq.~\eqref{eq:matrix_svgd} is first instantiated using the covariance
geometry and score estimates of DIAL-MPC, yielding \emph{SV-DIAL}.
We then introduce Annealed Particle Consensus (APC), which promotes
agreement among particles belonging to the same solution mode while
retaining separation between distinct modes.

\subsection{SV-DIAL: Extension of DIAL-MPC with Matrix SVGD}
\paragraph{DIAL covariance and local score}

Let $s=0,\ldots,N-1$ denote the optimization iteration and
$h=0,\ldots,H-1$ the control index.
We use the dual-loop covariance schedule of
DIAL-MPC~\cite{dialmpc_icra2025},
adapted to the indexing convention in Sec.~\ref{sec:problem_setting},
\begin{equation}
    \mat{\Sigma}_{s,h}
    =
    \exp\!\left(
        -\frac{s}{\beta_1 N}
        -
        \frac{H-1-h}{\beta_2(H-1)}
    \right)
    \mat{\Sigma}_{0},
    \label{eq:dial_covariance_schedule}
\end{equation}
where $\beta_1$ and $\beta_2$ control the optimization-iteration and action-level annealing rates, respectively, and
$\mat{\Sigma}_0\succ0$ denotes the nominal proposal covariance.
Setting $\mat{\Sigma}_0=\mat{I}$ recovers the isotropic covariance
schedule of DIAL-MPC after reindexing the annealing iteration and
using $H$ controls indexed by $0,\ldots,H-1$.

The complete trajectory covariance is
\begin{equation}
    \mat{\Sigma}_{s}
    =
    \operatorname{blkdiag}
    \left(
        \mat{\Sigma}_{s,0},
        \ldots,
        \mat{\Sigma}_{s,H-1}
    \right).
    \label{eq:dial_trajectory_covariance}
\end{equation}

For the unconstrained Gaussian smoothing in
Eq.~\eqref{eq:optimal_distribution_smoothed}, differentiation with
respect to $\vec{U}$ gives
\begin{equation}
    \begin{aligned}
        \mat{\Sigma}_{s}
        \nabla_{\vec{U}}
        \log p_{\mat{\Sigma}_{s}}(\vec{U})
        &=
        \frac{
            \mathbb{E}_{\vec{W}}
            \left[
                \vec{W}
                \exp\!\left(
                    -J(\vec{U}+\vec{W};\vec{x}_0)/\lambda
                \right)
            \right]
        }{
            \mathbb{E}_{\vec{W}}
            \left[
                \exp\!\left(
                    -J(\vec{U}+\vec{W};\vec{x}_0)/\lambda
                \right)
            \right]
        },
        \\
        &\qquad
        \vec{W}
        \sim
        \mathcal{N}
        (\vec{0},\mat{\Sigma}_{s}).
    \end{aligned}
    \label{eq:dial_score_identity}
\end{equation}
Thus, the covariance-preconditioned score can be estimated using the
same weighted Gaussian samples as MPPI~\cite{mppi_as_gradient_descent_lcss2026}.

For particle $i$, we draw $L$ perturbations
$\vec{W}_{i,l}\sim
\mathcal{N}(\vec{0},\mat{\Sigma}_{s})$ and form bounded candidates
\begin{equation}
    \widetilde{\vec{U}}_{i,l}
    =
    \Pi_{\mathcal{U}^{H}}
    \left(
        \vec{U}_i+\vec{W}_{i,l}
    \right).
    \label{eq:bounded_candidate}
\end{equation}
Their normalized cost weights are
\begin{equation}
    \omega_{i,l}
    =
    \frac{
        \exp\!\left(
            -J(\widetilde{\vec{U}}_{i,l};\vec{x}_0)/\lambda
        \right)
    }{
        \sum_{m=1}^{L}
        \exp\!\left(
            -J(\widetilde{\vec{U}}_{i,m};\vec{x}_0)/\lambda
        \right)
    }.
    \label{eq:dial_weights}
\end{equation}
We define the local DIAL displacement as
\begin{equation}
    \vec{d}_i
    :=
    \left(
    \sum_{l=1}^{L}
    \omega_{i,l}
    \widetilde{\vec{U}}_{i,l}
    \right)
    -
    \vec{U}_i.
    \label{eq:dial_displacement}
\end{equation}
When the control bounds are inactive,
Eq.~\eqref{eq:dial_displacement} is the Monte Carlo estimator of
Eq.~\eqref{eq:dial_score_identity},
\begin{equation}
    \vec{d}_i
    \approx
    \mat{\Sigma}_{s}
    \nabla_{\vec{U}_i}
    \log p_{\mat{\Sigma}_{s}}(\vec{U}_i).
    \label{eq:dial_score_approximation}
\end{equation}

\paragraph{Stein interaction}

To couple the control hypotheses, we measure their distance using the
same covariance geometry as the DIAL proposals.
The interaction associated with control index $h$ depends on the
control history up to $h$:
\begin{equation}
    D_{ij,h}^{2}
    :=
    \sum_{r=0}^{h}
    \left(
        \vec{u}_{i,r}-\vec{u}_{j,r}
    \right)^{\top}
    \mat{\Sigma}_{s,r}^{-1}
    \left(
        \vec{u}_{i,r}-\vec{u}_{j,r}
    \right).
    \label{eq:stein_distance}
\end{equation}
This construction ensures that the interaction acting on an early
control does not depend on differences occurring only later in the
prediction horizon.

A scalar kernel is constructed from the normalized $L^2$ overlap
between two Gaussian proposals with identical covariance. For the
distance in Eq.~\eqref{eq:stein_distance}, this gives
\begin{equation}
    k^{S}_{ij,h}
    :=
    \exp\!\left(
        -\frac{1}{4}
        D_{ij,h}^{2}
    \right).
    \label{eq:stein_kernel}
\end{equation}
Thus, inter-particle similarity is measured using the same covariance
geometry as the local DIAL proposals.

The corresponding matrix-valued kernel is
\begin{equation}
    \mat{K}_{s}(\vec{U}_j,\vec{U}_i)
    :=
    \operatorname{blkdiag}
    \left(
        \mat{\Sigma}_{s,0}k^{S}_{ij,0},
        \ldots,
        \mat{\Sigma}_{s,H-1}k^{S}_{ij,H-1}
    \right).
    \label{eq:matrix_kernel}
\end{equation}

Substituting the local DIAL score estimate
Eq.~\eqref{eq:dial_score_approximation} into
Eq.~\eqref{eq:matrix_svgd} yields the attraction term
\begin{equation}
    \vec{A}_{i,h}
    :=
    \frac{1}{M}
    \sum_{j=1}^{M}
    k^{S}_{ij,h}
    \vec{d}_{j,h}.
    \label{eq:stein_attraction}
\end{equation}
The kernel-divergence term follows from
\begin{equation}
    \mat{\Sigma}_{s,h}
    \nabla_{\vec{u}_{j,h}}
    k^{S}_{ij,h}
    =
    \frac{1}{2}
    k^{S}_{ij,h}
    \left(
        \vec{u}_{i,h}
        -
        \vec{u}_{j,h}
    \right),
    \label{eq:kernel_gradient}
\end{equation}
giving
\begin{equation}
    \vec{R}_{i,h}
    :=
    \frac{1}{2M}
    \sum_{j=1}^{M}
    k^{S}_{ij,h}
    \left(
        \vec{u}_{i,h}
        -
        \vec{u}_{j,h}
    \right).
    \label{eq:stein_repulsion}
\end{equation}
The resulting SV-DIAL transport is therefore
\begin{equation}
    \vec{v}^{\mathrm{SV\text{-}DIAL}}_{i,h}
    =
    \vec{A}_{i,h}
    +
    \vec{R}_{i,h}.
    \label{eq:sv_dial}
\end{equation}
The attraction shares locally estimated DIAL updates across similar
hypotheses, while the Stein term prevents the particle population
from collapsing to a single hypothesis.

\subsection{Annealed Particle Consensus}

SV-DIAL maintains multiple hypotheses through Stein repulsion.
However, persistent repulsion also prevents particles that represent
the same local solution mode from fully agreeing.
APC therefore introduces two complementary mechanisms:
(i) the Stein repulsion is reduced as the DIAL proposal contracts,
and (ii) an explicit local consensus term is added to attract only
nearby particles.

\paragraph{Repulsion tempering}

We summarize the current DIAL covariance scale by
\begin{equation}
    \tau_s
    :=
    \left(
        \frac{
            \det\mat{\Sigma}_{s}
        }{
            \det\mat{\Sigma}_{\mathrm{ref}}
        }
    \right)^{1/(H d_u)},
    \label{eq:annealing_temperature}
\end{equation}
where
\begin{equation}
    \mat{\Sigma}_{\mathrm{ref}}
    :=
    \operatorname{blkdiag}
    \left(
        \mat{\Sigma}_{0},
        \ldots,
        \mat{\Sigma}_{0}
    \right).
\end{equation}
For diagonal covariance,
$\tau_s$ is the geometric mean of the component-wise variance ratios.
It therefore provides a scalar measure of how strongly the current
DIAL proposal has contracted relative to its nominal scale.

We temper the Stein repulsion by
\begin{equation}
    \rho_{\alpha}(\tau_s)
    :=
    (1-\alpha)
    +
    \alpha\tau_s,
    \qquad
    0\leq\alpha\leq1.
    \label{eq:repulsion_tempering}
\end{equation}
Here $\alpha$ controls the degree of tempering:
$\alpha=0$ retains the ordinary SV-DIAL repulsion, while
$\alpha=1$ scales the repulsion directly with the DIAL covariance
temperature.
Importantly, only the repulsive term is tempered; the
objective-driven attraction remains unchanged.

\paragraph{Local consensus}

Tempering weakens the force that keeps nearby particles apart, but does not by itself drive them toward a common representative.
We therefore introduce a local mean-shift interaction using the same distance as the Stein kernel.

Specifically, we sharpen the Stein similarity by a selectivity
parameter $\kappa>0$,
\begin{equation}
    g^{\mathrm{APC}}_{ij,h}
    :=
    \left(
        k^{S}_{ij,h}
    \right)^{\kappa}
    =
    \exp\!\left(
        -\frac{\kappa}{4}
        D_{ij,h}^{2}
    \right).
    \label{eq:apc_kernel}
\end{equation}
The normalized local weights are
\begin{equation}
    \pi_{ij,h}
    :=
    \frac{
        g^{\mathrm{APC}}_{ij,h}
    }{
        \sum_{m=1}^{M}
        g^{\mathrm{APC}}_{im,h}
    },
    \label{eq:apc_weights}
\end{equation}
from which we define
\begin{equation}
    \bar{\vec{u}}^{\,\mathrm{APC}}_{i,h}
    :=
    \sum_{j=1}^{M}
    \pi_{ij,h}
    \vec{u}_{j,h},
    \label{eq:apc_mean}
\end{equation}
and the consensus displacement
\begin{equation}
    \vec{C}_{i,h}
    :=
    \bar{\vec{u}}^{\,\mathrm{APC}}_{i,h}
    -
    \vec{u}_{i,h}.
    \label{eq:consensus_displacement}
\end{equation}

Equation~\eqref{eq:apc_kernel} is a Gaussian mean-shift kernel on the
stacked control history
$(\vec{u}_0,\ldots,\vec{u}_h)$.
Its effective covariance is
\begin{equation}
    \mat{\Gamma}_{s,0:h}
    =
    \frac{2}{\kappa}
    \mat{\Sigma}_{s,0:h},
    \label{eq:consensus_covariance}
\end{equation}
where
$\mat{\Sigma}_{s,0:h}
=
\operatorname{blkdiag}
(\mat{\Sigma}_{s,0},\ldots,\mat{\Sigma}_{s,h})$.
Thus, $\kappa$ controls the spatial selectivity of consensus rather
than its force magnitude.
For $\kappa>1$, the consensus interaction is more localized than the
Stein interaction: particles that are close under the DIAL proposal
geometry are encouraged to agree, whereas sufficiently separated
hypotheses remain effectively decoupled.

\paragraph{Composite transport}

Combining repulsion tempering and local consensus gives the APC
velocity
\begin{equation}
    \vec{v}_{i,h}
    =
    \textcolor[HTML]{009E73}{\vec{A}_{i,h}}
    +
    \textcolor[HTML]{D55E00}{\rho_{\alpha}(\tau_s)\  \vec{R}_{i,h}}
    +
    \textcolor[HTML]{0072B2}{\gamma\ \vec{C}_{i,h}},
    \label{eq:apc_velocity}
\end{equation}
where $\gamma\geq0$ controls the magnitude of the consensus
displacement independently of its locality $\kappa$.
These three terms correspond to the \textcolor[HTML]{009E73}{objective-driven attraction}, \textcolor[HTML]{D55E00}{tempered Stein repulsion}, and \textcolor[HTML]{0072B2}{local consensus} illustrated in Fig.~\ref{fig:overview}, respectively.
The particle centers are updated using a common transport step
$\eta>0$,
\begin{equation}
    \vec{U}_{i}^{\,s+1}
    =
    \Pi_{\mathcal{U}^{H}}
    \left(
        \vec{U}_{i}^{\,s}
        +
        \eta
        \vec{v}_{i}^{\,s}
    \right).
    \label{eq:apc_update}
\end{equation}

The proposed formulation connects APC to both existing
sampling-based MPC methods and their Stein-variational extensions.
With a single particle and $\eta=1$, the interaction terms vanish and Eq.~\eqref{eq:apc_update} reduces to DIAL-MPC. Using a single optimization iteration with $\Sigma_{0,h}=\Sigma_0$ for all $h$ further reduces the update to MPPI. For multiple particles, disabling repulsion tempering and local consensus by setting $\alpha=0$ and $\gamma=0$ gives SV-DIAL. Applying the same construction without annealing
gives SV-MPPI.

The overall APC procedure is summarized in Algorithm~1.

\begin{algorithm}[t]
\caption{Annealed Particle Consensus (APC)}
\label{alg:apc}
\KwIn{
initial sequence $\vec{U}$;
particles $M$;
samples per particle $L$;
DIAL iterations $N$;
$\lambda,\alpha,\gamma,\kappa,\eta,\beta_1,\beta_2,\Sigma_0,\sigma_{\mathrm{init}}$
}
$\vec{U}_i \leftarrow \vec{U} + \vec{\xi}_i$,
$\quad
\vec{\xi}_i \sim
\mathcal{N}(\vec{0},\,\sigma_{\mathrm{init}}^2\mat{\Sigma}_{s=0})$,
$\quad i=1,\ldots,M$\;

\While{task not done}{
$\vec{x}_0 \leftarrow \texttt{GetState}()$\;
\For{$s=0$ \KwTo $N-1$}{
    Compute $\mat{\Sigma}_{s}$ and $\tau_s$\;

    \For{$i=1$ \KwTo $M$ \textnormal{in parallel}}{
        Sample
        $\vec{W}_{i,l}\sim
        \mathcal{N}(\vec{0},\mat{\Sigma}_{s})$,
        $l=1,\ldots,L$\;

        $\widetilde{\vec{U}}_{i,l}
        \leftarrow
        \Pi_{\mathcal{U}^{H}}
        (\vec{U}_i+\vec{W}_{i,l})$\;

        Evaluate
        $J_{i,l}
        \leftarrow
        J(\widetilde{\vec{U}}_{i,l};\vec{x}_0)$
        in parallel\;

        Compute $\omega_{i,l}$ by
        Eq.~\eqref{eq:dial_weights} and
        $\vec{d}_i$ by Eq.~\eqref{eq:dial_displacement}\;
    }

    Compute
    $\vec{A}_i$, $\vec{R}_i$, and $\vec{C}_i$
    using Eqs.~\eqref{eq:stein_attraction},
    \eqref{eq:stein_repulsion}, and
    \eqref{eq:consensus_displacement}\;

    \For{$i=1$ \KwTo $M$ \textnormal{in parallel}}{
        $\vec{v}_i
        \leftarrow
        \vec{A}_i
        +
        \rho_{\alpha}(\tau_s)\vec{R}_i
        +
        \gamma\vec{C}_i$\;

        $\vec{U}_i
        \leftarrow
        \Pi_{\mathcal{U}^{H}}
        (\vec{U}_i+\eta\vec{v}_i)$\;
    }
}

$i^{*}
\leftarrow
\arg\min_i J(\vec{U}_i;\vec{x}_0)$\;
Apply $\vec{u}_{i^{*},0}$\;

$\vec{U}_i
\leftarrow
\texttt{Shift}(\vec{U}_i),
\quad i=1,\ldots,M$\;
}
\end{algorithm}

\section{Experiments}

In this section, APC is evaluated across navigation and
quadruped locomotion tasks with different search characteristics.
The navigation experiments consider both unicycle and
four-wheel independent-drive-and-steering (4WIDS) vehicle
models in static and dynamic obstacle environments. 
The experiments also examine how task-specific parameter tuning changes the resulting search behavior, including its degree of multimodality. Finally, APC is evaluated on a real 4WIDS vehicle in an environment with dynamic obstacles.

\begin{table}[t]
  \centering
  \scriptsize
  \caption{Hyperparameters tuned for each algorithm.}
  \label{tab:tuned-parameters}
  \begin{tabular*}{0.96\linewidth}{@{\extracolsep{\fill}}lcccccc}
    \toprule
    Method
      & $\sigma_0$
      & $\lambda$
      & $(\beta_1,\beta_2)$
      & Rollout layout
      & $\eta$
      & $\kappa$ \\
    \midrule
    MPPI
      & \checkmark & \checkmark & --         & --        & --         & -- \\
    DIAL-MPC
      & \checkmark & \checkmark & \checkmark & $N$       & --         & -- \\
    SV-MPPI
      & \checkmark & \checkmark & --         & $(N,M,L)$ & \checkmark & -- \\
    SV-DIAL
      & \checkmark & \checkmark & \checkmark & $(N,M,L)$ & \checkmark & -- \\
    APC
      & \checkmark & \checkmark & \checkmark & $(N,M,L)$ & \checkmark & \checkmark \\
    \bottomrule
  \end{tabular*}

  \vspace{2pt}
  \parbox{\linewidth}{\scriptsize
    A check mark denotes optimization; a dash denotes a fixed or unused
    parameter.
    $N$, $M$, and $L$ denote the numbers of iterations, particles, and
    samples per particle, respectively.
    The $(\alpha,\gamma)$ are fixed, setting $(0,0)$ for
    SV-MPPI/SV-DIAL and $(1,1)$ for APC.
  }
\end{table}

\begin{table*}[t]
  \centering
  \caption{Unicycle navigation performance under different obstacle speeds.
  Values are reported as mean $\pm$ standard deviation.
  Bold values indicate the best mean value among the methods. }
  \label{tab:unicycle_nav}
  \setlength{\tabcolsep}{4.5pt}
  \renewcommand{\arraystretch}{1.15}
  \resizebox{\textwidth}{!}{%
    \begin{tabular}{clccccc}
      \toprule
      \textbf{Obstacle speed}
      & \textbf{Metric}
      & \textbf{MPPI}
      & \textbf{DIAL-MPC}
      & \textbf{SV-MPPI}
      & \textbf{SV-DIAL}
      & \textbf{APC} \\
      \midrule

      \multirow{3}{*}{$0.0$ [m/s]}
      & Score $\uparrow$
      & $10.484 \pm 2.272$
      & $10.445 \pm 2.275$
      & $10.011 \pm 2.325$
      & $10.208 \pm 2.244$
      & $\mathbf{11.074 \pm 1.929}$ \\

      & Goal rate [goals/min] $\uparrow$
      & $10.11 \pm 2.31$
      & $10.04 \pm 2.30$
      & $9.63 \pm 2.39$
      & $9.85 \pm 2.29$
      & $\mathbf{10.69 \pm 1.97}$ \\

      & Collision time fraction [\%] $\downarrow$
      & $\mathbf{0.00 \pm 0.00}$
      & $\mathbf{0.00 \pm 0.00}$
      & $\mathbf{0.00 \pm 0.00}$
      & $\mathbf{0.00 \pm 0.00}$
      & $\mathbf{0.00 \pm 0.00}$ \\

      \midrule

      \multirow{3}{*}{$0.5$ [m/s]}
      & Score $\uparrow$
      & $8.555 \pm 3.768$
      & $10.024 \pm 2.170$
      & $7.143 \pm 6.365$
      & $10.375 \pm 1.923$
      & $\mathbf{10.576 \pm 2.179}$ \\

      & Goal rate [goals/min] $\uparrow$
      & $10.41 \pm 1.08$
      & $10.70 \pm 1.06$
      & $9.98 \pm 1.44$
      & $10.92 \pm 1.12$
      & $\mathbf{11.22 \pm 1.13}$ \\

      & Collision time fraction [\%] $\downarrow$
      & $0.37 \pm 0.57$
      & $0.18 \pm 0.30$
      & $0.53 \pm 1.00$
      & $\mathbf{0.16 \pm 0.27}$
      & $0.18 \pm 0.26$ \\

      \bottomrule
    \end{tabular}%
  }
\end{table*}

\begin{table*}[t]
  \centering
  \caption{4WIDS navigation performance under different obstacle speeds.
  Values are reported as mean $\pm$ standard deviation.
  Bold values indicate the best mean value among the methods. }
  \label{tab:fwids_nav}
  \setlength{\tabcolsep}{4.5pt}
  \renewcommand{\arraystretch}{1.15}
  \resizebox{\textwidth}{!}{%
    \begin{tabular}{clccccc}
      \toprule
      \textbf{Obstacle speed}
      & \textbf{Metric}
      & \textbf{MPPI}
      & \textbf{DIAL-MPC}
      & \textbf{SV-MPPI}
      & \textbf{SV-DIAL}
      & \textbf{APC} \\
      \midrule

      \multirow{3}{*}{$0.0$ [m/s]}
      & Score $\uparrow$
      & $6.358 \pm 2.629$
      & $6.645 \pm 2.676$
      & $7.027 \pm 2.318$
      & $\mathbf{7.473 \pm 2.368}$
      & $6.791 \pm 2.241$ \\

      & Goal rate [goals/min] $\uparrow$
      & $5.97 \pm 2.73$
      & $6.18 \pm 2.74$
      & $6.61 \pm 2.39$
      & $\mathbf{7.06 \pm 2.44}$
      & $6.33 \pm 2.29$ \\

      & Collision time fraction [\%] $\downarrow$
      & $\mathbf{0.00 \pm 0.00}$
      & $\mathbf{0.00 \pm 0.00}$
      & $\mathbf{0.00 \pm 0.00}$
      & $\mathbf{0.00 \pm 0.00}$
      & $\mathbf{0.00 \pm 0.00}$ \\

      \midrule

      \multirow{3}{*}{$0.5$ [m/s]}
      & Score $\uparrow$
      & $4.948 \pm 3.967$
      & $5.327 \pm 3.381$
      & $4.640 \pm 3.970$
      & $4.729 \pm 4.161$
      & $\mathbf{6.137 \pm 3.059}$ \\

      & Goal rate [goals/min] $\uparrow$
      & $7.57 \pm 1.16$
      & $7.32 \pm 1.25$
      & $7.51 \pm 0.96$
      & $7.57 \pm 1.03$
      & $\mathbf{7.94 \pm 1.14}$ \\

      & Collision time fraction [\%] $\downarrow$
      & $0.49 \pm 0.59$
      & $0.40 \pm 0.49$
      & $0.55 \pm 0.63$
      & $0.54 \pm 0.65$
      & $\mathbf{0.38 \pm 0.47}$ \\

      \bottomrule
    \end{tabular}%
  }
\end{table*}

\subsection{Simulation Experiments}

\subsubsection{Simulation Benchmark Setup}
To enable a fair comparison under extensive task-specific tuning, we optimize the hyperparameters shown in Table~\ref{tab:tuned-parameters} for each method using Optuna~\cite{optuna}.
For each method on each task, 1,000 optimization trials are conducted independently, with each trial scored by averaging performance over four episodes. 
The best-performing parameter set is then evaluated over 100 episodes to obtain the final score. 
To maintain a comparable computational cost across methods, the total number of sampled rollouts ($N \times M \times L$) per planning step is fixed at 2,048. %
To reduce the dimensionality of the sampling space, control sequences are parameterized by a smaller set of control knots and interpolated over the planning horizon using a uniform cubic Catmull--Rom spline.
All sampling-based algorithms are implemented in JAX~\cite{jax} and parallelized on a GPU for efficient computation.

\subsubsection{Navigation Task} 
We consider a fixed-duration multi-goal navigation task in a dynamic obstacle field, where a new collision-free goal is sampled after the current goal is reached.
We evaluate the same task with two robot models: a unicycle model controlled by forward velocity $v_x$ and yaw rate $\omega$, and a 4WIDS vehicle controlled by planar translational velocity $(v_x,v_y)$ and yaw rate $\omega$.

At each MPC update, the planner minimizes a finite-horizon cost that accounts for distance to the goal, obstacles, control magnitude and abrupt command changes, and violations of control limits or map boundaries.
For 4WIDS, an additional term discourages large changes in wheel steering angles and drive speeds.
The MPC cost is shared across all planners, while planner hyperparameters are tuned using a separate episode-level score,
\begin{equation}
S_{\mathrm{nav}}
=
P
-
10T_{\mathrm{coll}}
-
0.25E_{\mathrm{smooth}},
\end{equation}
where $P$ combines the number of reached goals with progress toward the final unreached goal, and $T_{\mathrm{coll}}$ is the time spent in collision.
To encourage smooth motion and discourage abrupt command changes, $E_{\mathrm{smooth}}$ is defined as the mean squared change between consecutive control commands, normalized by the allowable range of each control input.
A higher $S_{\mathrm{nav}}$ is better, rewarding navigation progress while penalizing collisions and non-smooth control.

\subsubsection{Quadruped Locomotion Task}

We consider a fixed-duration locomotion task for the Go2 quadruped, where the robot tracks a time-varying reference motion throughout each episode.
The reference is specified by the body twist $(v_x^*,v_y^*,\omega^*)$, consisting of forward and lateral velocities and yaw rate.
During each episode, these reference commands vary randomly to evaluate continuous motion-tracking performance.
At each MPC update, the planner minimizes a finite-horizon locomotion cost that accounts for motion tracking, upright posture, base height, and the gait prior.

Planner hyperparameters are tuned using an episode-level score that accounts for both tracking accuracy and falls,
\begin{equation}
S_{\mathrm{loco}}
=
-E_{\mathrm{track}}
-
I_{\mathrm{fall}}
\left[
10
+
5(1-R_{\mathrm{surv}})
\right],
\end{equation}
where $E_{\mathrm{track}}$ is the normalized root-mean-square tracking error between the commanded and measured $v_x$, $v_y$, and $\omega$.
Here, $I_{\mathrm{fall}}$ indicates whether the robot falls, and $R_{\mathrm{surv}}$ denotes the fraction of the scheduled episode duration completed before a fall.
Unlike in the navigation task, the episode score contains no smoothness term, since changes in the commanded body motion are part of the tracking task rather than behavior to suppress.
A higher $S_{\mathrm{loco}}$ therefore indicates more accurate tracking of the commanded motion while maintaining stable, fall-free locomotion.

\begin{table}[t]\centering
\small \setlength{\tabcolsep}{1pt} \begin{tabular}{lrrr}
\toprule
Method & Score ($\uparrow$) & Success [\%] ($\uparrow$) & Calc. Time [ms] ($\downarrow$) \\
\midrule
MPPI & $-6.400 \pm 6.288$ & $50.0$ & $ \mathbf{18.17 \pm 1.80}$ \\
DIAL-MPC & $-5.708 \pm 6.141$ & $55.0$ & $ 27.35 \pm 2.35$ \\
SV-MPPI & $-3.282 \pm 5.343$ & $75.0$ & $ 34.38 \pm 1.43$ \\
SV-DIAL & $-6.564 \pm 6.301$ & $49.0$ & $ 35.15 \pm 3.89$ \\
\bf{APC} & $\mathbf{-2.582 \pm 4.926}$ & $\mathbf{81.0}$ & $ 34.93 \pm 3.94$ \\
\bottomrule
\end{tabular}
\caption{Results for quadruped walking with the Unitree Go2 on terrain with local height variations of up to 5 cm. APC achieves the best score and success rate. Calc. Time denotes computation time measured on a desktop PC equipped with an Intel Core Ultra 9 285K CPU and an NVIDIA GeForce RTX 5080 GPU.}
\label{tab:quadruped_walk_compact}
\end{table}

\begin{figure}[t]
\centering
\includegraphics[width=1.0\linewidth]{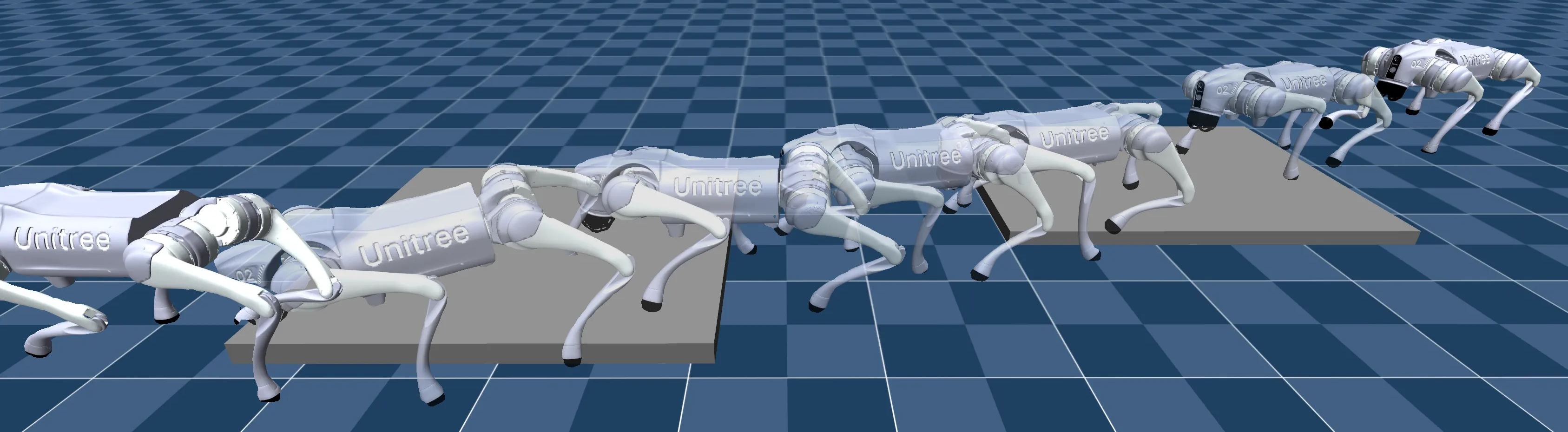}
\caption{APC-controlled quadruped locomotion over mildly uneven terrain with low raised blocks as perturbations.} 
\label{fig:koma_quadruped_apc}
\vspace{-5mm}
\end{figure}

\subsubsection{Performance Comparison}

Across Tables~\ref{tab:unicycle_nav}, \ref{tab:fwids_nav}, and \ref{tab:quadruped_walk_compact}, APC achieved consistently strong performance compared with the other sampling-based optimization methods. 
Its advantage was observed across tasks with substantially different exploration requirements, from vehicle navigation (Tables~\ref{tab:unicycle_nav} and \ref{tab:fwids_nav}) to quadruped locomotion (Table~\ref{tab:quadruped_walk_compact}, Fig.~\ref{fig:koma_quadruped_apc}).

\begin{figure}[t]
\centering
\includegraphics[width=0.9\linewidth]{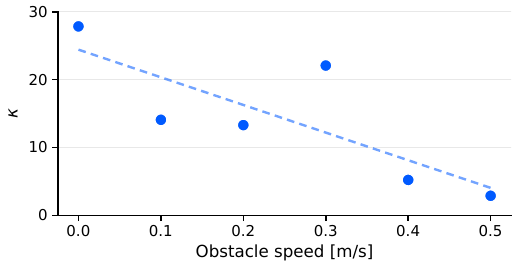}
\caption{Tuned APC parameter $\kappa$ versus obstacle speed in the unicycle navigation task. The tuned $\kappa$ generally decreases as the obstacle speed increases, indicating a broader consensus interaction.}
\label{fig:kappa_vs_obstacle_speed_on_unicycle_nav}
\vspace{-5mm}
\end{figure}

The comparison with SV-DIAL highlights the effect of the consensus-oriented mechanisms introduced in APC. SV-DIAL performed well on the navigation tasks and even outperformed APC in the 4WIDS task with an obstacle speed of $0.0$. This suggests that preserving multiple candidate modes is particularly useful for navigation. However, the preferred degree of multimodality also varied within the same task. In the unicycle navigation task, the tuned $\kappa$ tended to decrease as the obstacle speed increased, indicating a shift toward broader consensus interaction (Fig.~\ref{fig:kappa_vs_obstacle_speed_on_unicycle_nav}).
One possible explanation is that, as obstacles move faster, a temporarily blocked path becomes available again sooner, reducing the benefit of maintaining strongly separated alternative paths.
In the quadruped task, an even smaller $\kappa$ was selected, resulting in a broader consensus across particles. 
In this higher-dimensional search space, concentrating a limited sampling budget around promising hypotheses was more effective than maintaining broad particle diversity.

The navigation results also indicate the benefit of the annealing mechanism introduced in DIAL-MPC. 
DIAL-MPC mostly outperformed MPPI, and SV-DIAL showed a similar improvement over SV-MPPI. 
This trend suggests that annealing provides a complementary
source of improvement to the consensus mechanism introduced in APC.

\subsubsection{Qualitative Analysis of Predicted Trajectories}

\begin{figure}[t]
\centering
\includegraphics[width=0.9\linewidth]{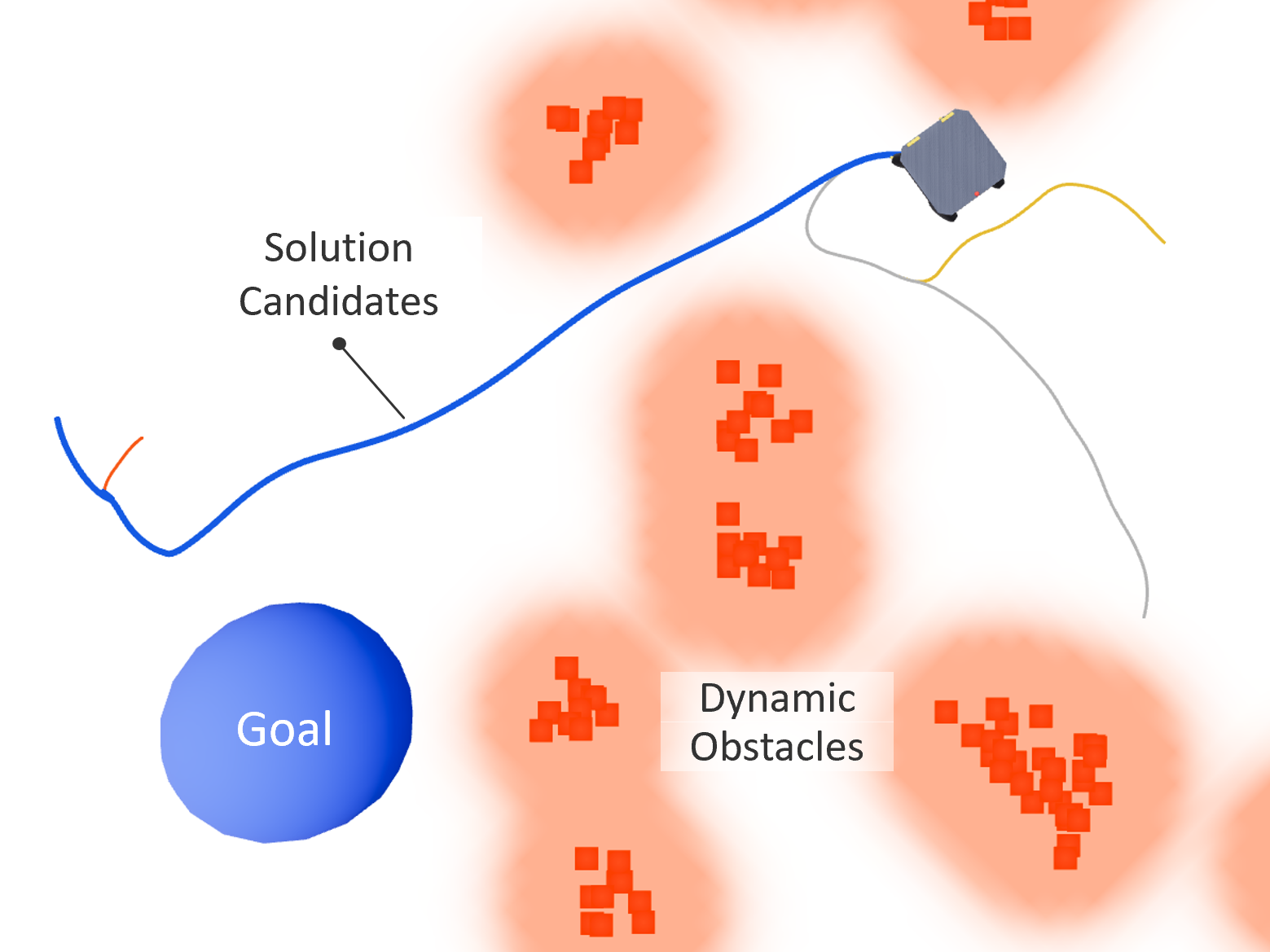} %
\caption{APC can naturally yield tree-like predicted trajectory candidates without explicit mode clustering, through its design principles of intra-mode consensus and inter-mode separation.}
\label{fig:sim_nav_natural_tree_like_structure}
\vspace{-3mm}
\end{figure}

Fig.~\ref{fig:sim_nav_natural_tree_like_structure} shows the predicted trajectories generated by APC during navigation. The particles naturally form several distinct branches corresponding to alternative motion hypotheses. Within each branch, the trajectories become concentrated, while diversity is preserved across different branches.

Notably, this tree-like structure emerges without explicit clustering or tree construction. This behavior reflects the design of APC: trajectories corresponding to a similar motion hypothesis are encouraged to reach consensus, whereas trajectories associated with different hypotheses remain separated. As a result, APC can represent multiple distinct future possibilities while avoiding unnecessary dispersion within each possibility.

\begin{figure}[t]
\centering
\includegraphics[width=0.9\linewidth]{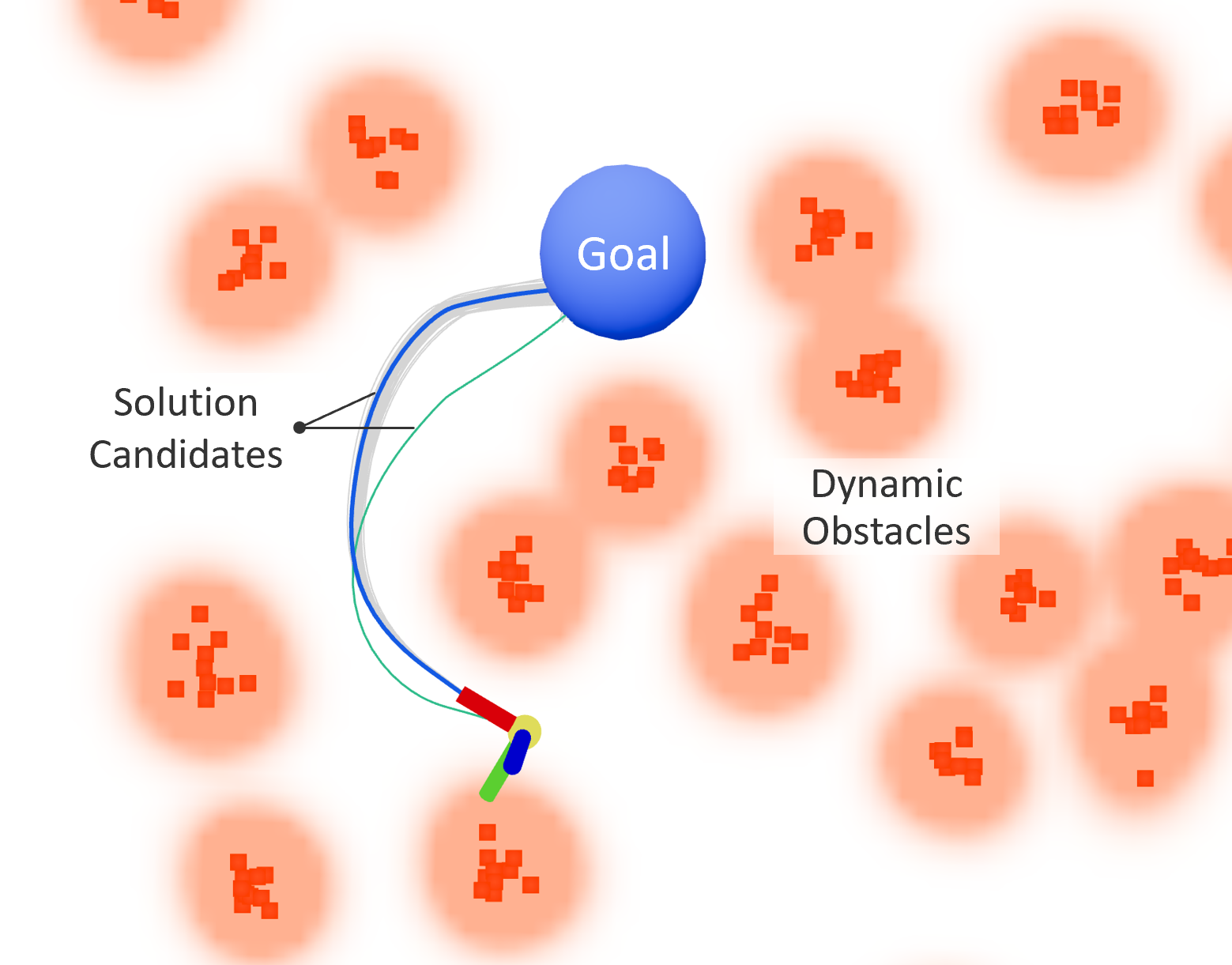} %
\caption{An example of candidate trajectories produced by SV-DIAL for unicycle navigation. SV-DIAL tends to maintain separation even between nearby modes, resulting in two clearly distinct predicted trajectories that nevertheless head in roughly the same direction.}
\label{fig:sim_nav_svdial_unicycle}
\vspace{-3mm}
\end{figure}

In contrast, Fig.~\ref{fig:sim_nav_svdial_unicycle} shows an example of the predicted trajectories generated by SV-DIAL. Even when two trajectory groups correspond to similar future motions and head in approximately the same direction, SV-DIAL tends to maintain a clear separation between them. This contrasts with APC, where nearby trajectories associated with the same motion hypothesis tend to consolidate into a common branch. These examples highlight the qualitative difference between maintaining particle-level diversity and organizing that diversity into concentrated, mode-level trajectory hypotheses.

\subsubsection{Ablation Study}

\begin{table}[t]
  \centering
  \scriptsize
  \caption{Ablation of repulsion tempering and local consensus for
  4WIDS navigation with dynamic obstacles moving at $0.5\ \mathrm{m/s}$.}
  \label{tab:apc_ablation}
  \begin{tabular*}{\linewidth}
    {@{\extracolsep{\fill}}lccc@{}}
    \toprule
    Method & $\alpha$ & $\gamma$ & Score ($\uparrow$) \\
    \midrule
    SV-DIAL
      & $0$ & $0$ & $4.729 \pm 4.161$ \\
    SV-DIAL + repulsion tempering
      & $1$ & $0$ & $2.800 \pm 4.914$ \\
    SV-DIAL + local consensus
      & $0$ & $1$ & $6.116 \pm 3.129$ \\
    APC
      & $1$ & $1$ & $\mathbf{6.137 \pm 3.059}$ \\
    \bottomrule
  \end{tabular*}
  \par\vspace{3pt}
  \parbox{\linewidth}{\scriptsize
    For each fixed $(\alpha,\gamma)$ configuration, all remaining
    hyperparameters were tuned independently.
  }
\end{table}

APC augments SV-DIAL with two mechanisms: repulsion tempering and
local consensus. To isolate their contributions, we evaluate all four
combinations of $\alpha$ and $\gamma$ on the 4WIDS navigation task
with dynamic obstacles moving at $0.5\ \mathrm{m/s}$.
All variants use the same optimization and
evaluation protocol as the main experiments.

As shown in Table~\ref{tab:apc_ablation}, APC achieved the highest
mean score. 
Local consensus provided most of the observed improvement over SV-DIAL, whereas repulsion tempering alone did not improve performance in this task.
Combining both mechanisms yielded a slightly higher mean score than consensus alone.

\subsection{Real-World Experiments}
We further evaluated APC on a real robotic platform to demonstrate its applicability to navigation in environments with dynamic obstacles. Experiments were conducted with a 4WIDS vehicle (from Vstone) equipped with a Livox Mid-360 3D LiDAR and an onboard laptop. A Kachaka mobile robot (from Preferred Robotics) served as a dynamic obstacle and repeatedly crossed the vehicle's path at approximately $0.5\ \mathrm{m/s}$.

\begin{figure}[t]
\centering
\includegraphics[width=1.0\linewidth]{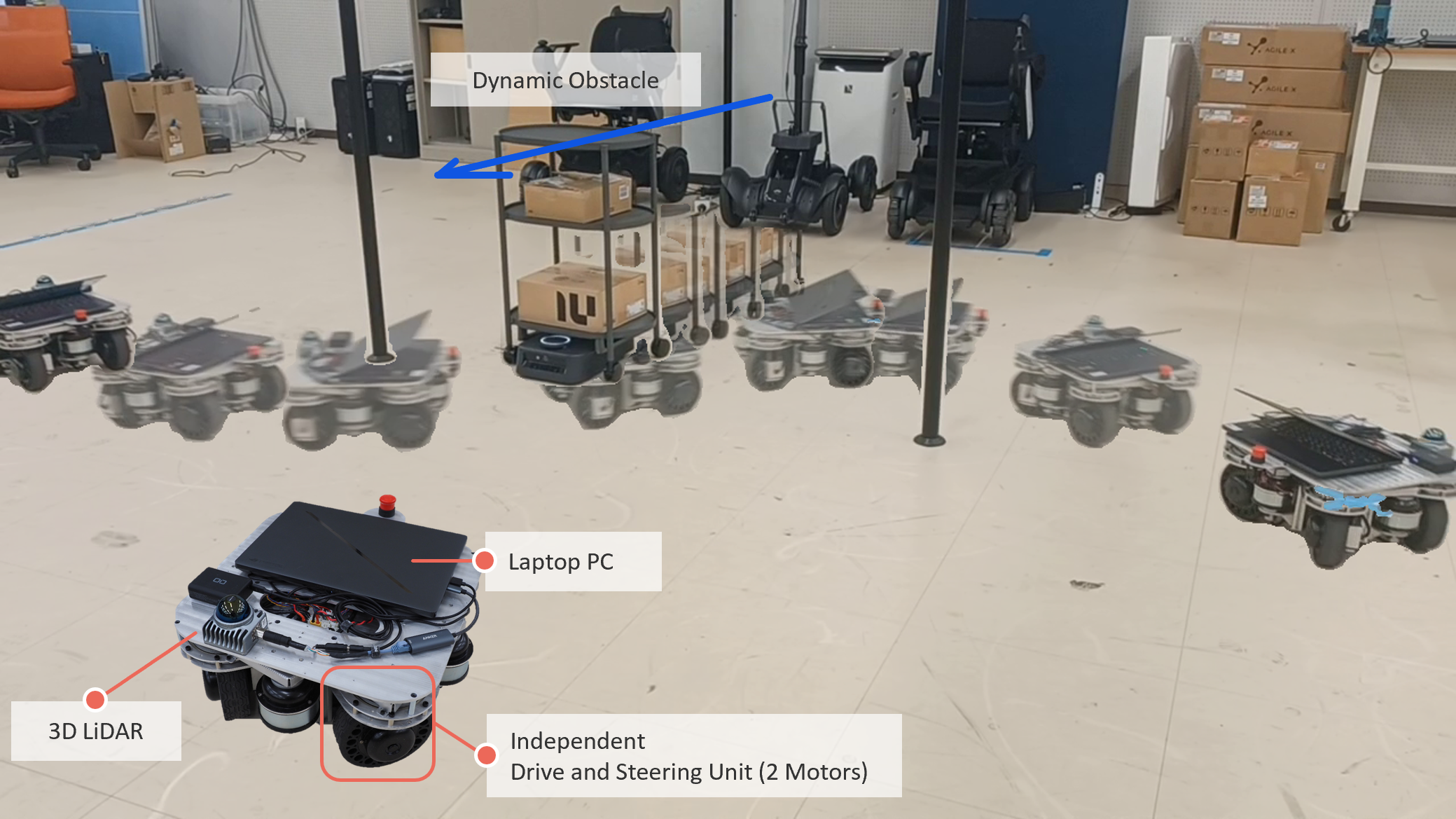} %
\caption{Real-world navigation of a 4WIDS vehicle in the presence of a dynamic obstacle. The vehicle smoothly avoids a mobile robot transporting a loaded shelf and subsequently continues toward the goal.}
\label{fig:fwids_real_demo}
\vspace{-1mm}
\end{figure}

As shown in Fig.~\ref{fig:fwids_real_demo}, the vehicle successfully reached the goal while avoiding two static poles and the moving robot, resulting in a smooth and collision-free trajectory. As further illustrated in Fig.~\ref{fig:teaser}, the vehicle also successfully navigated among multiple walking pedestrians, providing a qualitative demonstration.

The average computation time was $3.3\ \mathrm{ms}$ per control step during the experiment, well below the $40\ \mathrm{ms}$ control period at $25\ \mathrm{Hz}$. We used the same APC parameters as those tuned in simulation for the 4WIDS vehicle with a dynamic obstacle moving at $0.5\ \mathrm{m/s}$. These results demonstrate real-time operation on the physical platform without retuning.

\section{Conclusion}

This paper introduced Annealed Particle Consensus (APC), which promotes consensus within each mode while preserving diversity across modes. APC provides a unified framework that smoothly adjusts exploration from focused exploitation of a single mode to exploration across multiple modes.
Experiments across different robotic systems and tasks showed that the desirable level of multimodality depends on the robot dynamics and task structure. They also showed that APC can achieve suitable exploration behavior and competitive control performance through automatic parameter tuning. We further validated APC on a real vehicle navigating in an environment with dynamic obstacles.
Future work will investigate online adaptation of exploration multimodality according to the situation.

\bibliographystyle{IEEEtran}
\bibliography{ref}

\end{document}